\pdfoutput=1
\documentclass[letterpaper,10pt,conference]{ieeeconf}
\IEEEoverridecommandlockouts
\usepackage{cite}
\usepackage{amsmath,amssymb,amsfonts}
\usepackage{bm}
\usepackage{algorithmic}
\usepackage{import}
\usepackage{graphicx}
\usepackage{textcomp}
\usepackage{xcolor}
\usepackage[outline]{contour}
\usepackage{transparent}
\usepackage{multirow}
\usepackage{siunitx} \DeclareSIUnit{\litre}{L} \DeclareSIUnit\bar{bar} 
\usepackage{csquotes}
\usepackage{placeins}
\usepackage{tikz}
\usepackage{pgfplots}
\pgfplotsset{compat=1.18}
\usetikzlibrary{arrows.meta,positioning,calc}
\usepackage{hyperref}
\hypersetup{hidelinks,pdftitle={VarValve: an adjustable membrane valve},pdfauthor={Nikola Velimirovic, Arjen Houweling, C. David Remy}}

\title{VarValve: An Adjustable Membrane Valve for Fluidic Control in Soft Robots}
\author{Nikola Velimirovi\'c${}^{1, *}$, Arjen Houweling${}^{2}$, C. David Remy${}^{1}$%
\thanks{$1$:~Institute for Adaptive Mechanical Systems, University of Stuttgart, Germany.
\texttt{\{velimirovic, remy\}@iams.uni-stuttgart.de}}%
\thanks{$2$:~ZWE Robotics, Max Planck Institute for Intelligent Systems, Germany.
\texttt{houweling@is.mpg.de}}%
}

\begin{document}

\onecolumn
\thispagestyle{empty}

\vspace*{6mm}

\begin{center}
    This preprint was submitted for publication in the \textit{IEEE International Conference on Soft Robotics (RoboSoft 2027)}.\\[3mm]
    First submission: 30 October 2026\\[3mm]
    \href{https://robosoft27.com/}{https://robosoft27.com/}
\end{center}

\vspace*{\fill}

\clearpage
\twocolumn

\maketitle
\begin{abstract}
Fluidic control in soft robots requires valve characteristics matched to circuit pressure and flow requirements.
A seat geometry chosen during fabrication fixes these characteristics, and manufacturing inaccuracies can shift them.
This paper presents \emph{VarValve}, a pressure-operated membrane valve whose seat height can be adjusted after assembly through a threaded interface.
We measured forward steady flow over 64 seat heights and fitted an existing steady-flow model to each setting with enough open-flow data.
As the seat height increased from \SI{0}{\milli\metre} to \SI{1.17}{\milli\metre}, the fitted closing and transition pressures rose by an average of \SI{146}{\kilo\pascal\per\milli\metre} and \SI{179}{\kilo\pascal\per\milli\metre}, reaching \SI{168}{\kilo\pascal} and \SI{226}{\kilo\pascal}.
The fixed resistance stayed near \SI{0.26}{\kilo\pascal\second\per\milli\gram} over most settings.
At negative seat heights, the closing and transition pressures rose only slightly and the fitting errors were larger.
Seat adjustment could thus help match one assembled valve to a fluidic circuit's requirements, where its dynamic behavior remains to be tested.
\end{abstract}

\section{Introduction}
\label{sec:introduction}

Fluid-driven soft robots use pressurized fluids to create targeted deformations of hollow compliant structures.
Embedded in these structures are patterned stiffening elements, such as fibers or plates, that shape the motion and direct the resulting forces.
The intrinsic softness can accommodate interactions with irregular shapes and enable tasks such as grasping delicate objects~\cite{Ilievski2011} or locomotion through confined spaces~\cite{Shepherd2011}.
In addition, these structures can be fabricated inexpensively by molding elastomers~\cite{Mosadegh2014} and thus hold great potential for systems with many actuator cells that create intricate, distributed motion.

To realize this potential, we need to solve the problem of how to route pressurized fluids to these structures, especially if the number of individual actuator cells grows.
Architectures that connect each actuator cell to dedicated external control hardware only work for tethered systems and require an increasing number of fluid lines. 
The resulting tubing and valve hardware consume space and complicate integration, creating the \textit{piping problem}~\cite{dai2024valves}.
A possible route toward controlling many actuator cells with fewer external fluid connections is the integration of fluidic logic and distributed valving into the soft robot.
Local, decentralized valves can regulate actuator flow from a shared fluid supply,
and fluidic circuits can process~\cite{preston2019logic,Song2021} and multiplex~\cite{bartlett2020demultiplexer} fluidic signals through logic and memory.

\begin{figure*}[t!]
	\centering
    \normalsize
    \def\svgwidth{\textwidth}
    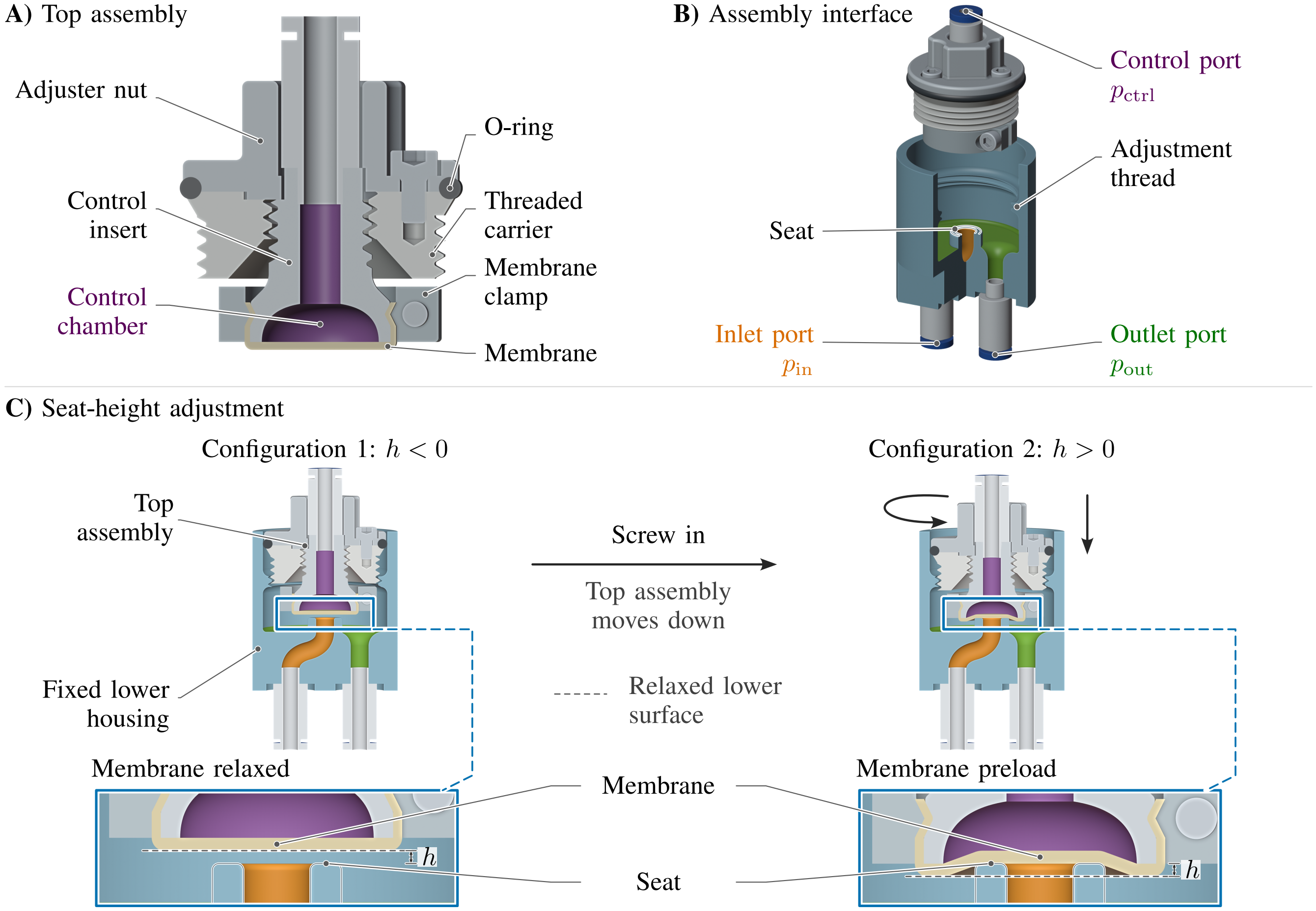%
	\caption{VarValve design and seat-height adjustment.
		A) Section through the top assembly.
		B) Separated assembly showing the seat, threaded interface, and pressure ports.
		C) Matched assembled sections and enlarged interface details before contact (configuration 1, $h<0$) and with geometric preload (configuration 2, $h>0$).
		Screwing in the top assembly lowers the membrane over the fixed lower housing and seat.
		Dashed lines in the details mark the relaxed membrane's lower surface; $h=0$ denotes first contact.
		Chamber colors identify inlet (orange), outlet (green), and control (purple).
	}
	\label{fig:design}
\end{figure*}

Such fluidic circuits require fluid-driven valves with carefully selected characteristics.
Opening and closing thresholds must suit the available pressure signals, while flow resistance influences how rapidly a connected volume charges or vents~\cite{vasios2020viscous}.
Analog circuits, such as amplifiers and regulators, are particularly sensitive to these characteristics.
A seat geometry chosen during fabrication fixes these characteristics, and manufacturing inaccuracies can shift them in the assembled valve.
The ability to adjust them after assembly can provide a way to match the actual valve behavior to circuit requirements.
In this paper, we introduce \emph{VarValve}, an architecture that enables tuning of an assembled membrane valve's pressure-flow characteristic through a mechanical adjustment of the seat height (Figure~\ref{fig:design}).

This valve design builds on prior work that has developed high-flow valve architectures and several mechanisms for selecting or tuning valve characteristics.
Dai et al.~\cite{dai2024valves} characterized pressure-operated, high-flow membrane valves and showed how manufactured seat height influences their opening behavior.
Velimirovic et al.~\cite{velimirovic2026mvalve} integrated a miniature solenoid pilot with a high-flow membrane valve in the MValve, combining local flow amplification with electronic control.
Other tuning mechanisms include printed geometry and material stiffness in the bistable valves of Wang et al.~\cite{wang2022bistable} and elastic restraint in the programmable valves of Decker et al.~\cite{decker2022programmable}.
These precedents establish both fabrication-based selection and adjustment after assembly.
For the high-flow membrane architecture, the question is how an adjustable seat height changes the continuous pressure-flow characteristic within one assembled valve.

The remainder of this paper is structured as follows:
Section~\ref{sec:methods} describes the valve design, manufacturing and operating principle, together with the model and parameter-identification method;
Section~\ref{sec:experiments} presents the setup and experiments used to characterize valve functionality and adjustment;
Section~\ref{sec:results} examines the measured pressure-flow characteristics across seat settings and the agreement with the fitted model;
Finally, Section~\ref{sec:discussion} discusses the findings and limitations, concludes the study, and outlines subsequent circuit integration and dynamic evaluation.

\section{Methods}
\label{sec:methods}

Membrane valves regulate flow by pressure-driven deformation of a membrane against a valve seat.
Inlet and outlet pressures promote opening, while control pressure promotes closure~\cite{dai2024valves}.
VarValve adds a threaded adjustment that sets the membrane's position relative to the seat.

\subsection{Design and Manufacturing}
VarValve adjusts the seat height through a threaded interface between the top assembly and lower housing (Figure~\ref{fig:design}).
The top assembly comprises a control insert, membrane clamp, threaded carrier, and adjuster nut.
The lower housing contains an axisymmetric port layout with a central inlet, a surrounding outlet chamber, and a seat separating them.
Rotating the adjustment interface translates the top assembly relative to the seat, providing a configurable geometry within the same assembly.
We used separate control-insert, threaded-carrier and adjuster-nut parts to simplify membrane clamping during assembly.

The adjustment thread has a pitch of \SI{1}{\milli\metre} and the design accommodates seat heights from ${h=\SI{-0.6}{\milli\metre}}$ to $h=\SI{2}{\milli\metre}$.
The threaded carrier maintains engagement over this range, and an O-ring clamped between threaded carrier and adjuster seals the interface throughout the motion.
The adjuster nut is operated with a \SI{10}{\milli\metre} socket.

The total height of the top assembly is \SI{16.5}{\milli\metre}, with a maximum diameter (disregarding the \mbox{O-ring}) of \SI{17.6}{\milli\metre}.
The threaded carrier has a thread height of \SI{4}{\milli\metre}, and the control chamber diameter is \SI{7.5}{\milli\metre}.
The lower chamber, which is comprised of both inlet and outlet chambers, has a total diameter of \SI{18}{\milli\metre}.
The inlet and outlet port diameters are each \SI{2.6}{\milli\metre}, and the seat has a wall thickness of \SI{1.2}{\milli\metre}.

Fabrication combines resin-printed rigid components with a clamped nitrile butadiene rubber (NBR) sheet membrane.
The rigid components were printed on a Formlabs Form~4, using Tough~1500~V2 resin for all parts of the top assembly and Clear~V5 resin for the lower housing.
The membrane is cut from \SI{0.5}{\milli\metre}-thick RCT-SH65 Super NBR sheet with a specified Shore A hardness of \num{65}.
An external membrane-sheet holder positions the sheet on the control insert before clamping and trimming.

Assembly clamps the membrane and seals the connections between the printed components.
An M1.6 screw clamps the membrane onto the control insert, and excess sheet is trimmed.
PTFE tape seals the thread between control insert and threaded carrier.
Three M1.6 screws fix the adjuster nut and clamp the O-ring.
Festo QSM fittings connect all ports.

\subsection{Operating Principle}\label{sec:methods-operating-principle}
The valve opens when the pressure-induced opening force overcomes the membrane's restoring force at the seat.
Inlet and outlet pressures act on the flow side of the membrane, while control pressure acts in the closing direction.
Contact of the membrane with the seat blocks the flow path; displacement away from the seat creates a gap connecting the inlet and outlet chambers, permitting fluid flow.

Translating the top assembly changes the seat height $h$, defined as the signed height of the seat relative to the relaxed membrane's lower surface, and thus changes the corresponding pressure-flow characteristic.
Figure~\ref{fig:design}C illustrates this translation and its effect on the membrane preload:
For $h<0$, the seat lies below the relaxed surface and a gap remains (Config. 1);
At $h=0$, the relaxed membrane comes into contact with the seat;
For $h>0$, the seat displaces the membrane above its relaxed plane and introduces geometric preload (Config. 2).

Seat height and membrane opening refer to different geometric coordinates.
The membrane gap above the seat is $d\geq0$, with $d=0$ corresponding to a closed valve.
Thus, the total signed membrane deflection from its relaxed position is $h+d$.

\subsection{Valve Model}
To quantify the influence of the seat height on the valve's mass flow characteristic, we use a membrane valve model.
This characterization is based on the reduced steady-flow model of~\cite{dai2024valves}, from which we also adapted the terminology.
The key equations are summarized here.
The model approximates the distributed membrane loading with discrete port pressures $p_\mathrm{in}$, $p_\mathrm{out}$, and $p_\mathrm{ctrl}$ acting on the respective areas.
The resulting \emph{equivalent pressure difference} is
\begin{equation}
  \Delta p=a_\mathrm{in}p_\mathrm{in}
       +a_\mathrm{out}p_\mathrm{out}-p_\mathrm{ctrl},
  \label{eq:opening-drive}
\end{equation}
where $a_\mathrm{in}$ and $a_\mathrm{out}$ are \emph{effective areas}, which are normalized by the effective control area.

The flow law combines a \emph{fixed resistance} ($R_\mathrm{f}$) with a gap-dependent \emph{variable resistance} ($R_\mathrm{v}$) to give the total resistance $R$.
For steady, isothermal ideal-gas flow under a quadratic-loss approximation, mass flow rate $\dot{m}$ is given by
\begin{equation}
  \begin{aligned}
    \dot{m} &= \frac{1}{R}\sqrt{p_\mathrm{in}^2 - p_\mathrm{out}^2} \text{, with } R = \sqrt{R_\mathrm{f}^2 + R_\mathrm{v}^2}.
  \end{aligned}
  \label{eq:flow-head}
\end{equation}
The pressures in \eqref{eq:flow-head} are absolute, and the flow-pressure relationship holds only for forward-flow with $p_\mathrm{in}>p_\mathrm{out}$.

The opening characteristic is summarized by a \emph{closing pressure} $p_\mathrm{close}$, \emph{transition pressure} $p_\mathrm{trans}$, and \emph{exponent} ${e>0}$, with $p_\mathrm{trans}>p_\mathrm{close}$.
These parameters are defined such that 
\begin{equation}
    R_\mathrm{v} = R_\mathrm{f} \left( \frac{\Delta p-p_\mathrm{close}}{p_\mathrm{trans}-p_\mathrm{close}} \right)^{-e}
\end{equation}
\noindent for all $\Delta p > p_\mathrm{close}$. With this, mass flow through the valve is given as
\begin{equation}
  \dot m=\begin{cases}
    0, & \Delta p\leq p_\mathrm{close},\\[2pt]
    \displaystyle
       \sqrt{\frac{p_\mathrm{in}^2 - p_\mathrm{out}^2}{R_\mathrm{f}^2 + R_\mathrm{v}^2}}, & \Delta p>p_\mathrm{close}.
  \end{cases}
  \label{eq:valve-model}
\end{equation}

The physical meaning of the six parameters is as follows:
$a_\mathrm{in}$ and $a_\mathrm{out}$ define the relative contribution of inlet and outlet pressure to the force balance across the membrane.
In theory, they should add up to $1$, but as they are identified separately, this is not a fixed constraint;
$R_\mathrm{f}$ is the fixed resistance of the internal conduits and the inlet/outlet ports.
The total resistance approaches $R_\mathrm{f}$ as the valve fully opens;
$p_\mathrm{close}$ is the boundary value of $\Delta p$ between open and closed;
$p_\mathrm{trans}$ is the value of $\Delta p$ when the variable resistance $R_\mathrm{v}$ is equal to the fixed resistance $R_\mathrm{f}$.
At this pressure, the conductance reaches $1/\sqrt{2}\approx71\%$ of its limiting value $R_\mathrm{f}^{-1}$;
The exponent $e$ combines membrane mechanics and gap-dependent flow resistance and describes the shape of the opening characteristic.

\subsection{Parameter Identification}
\label{sec:identification}
We identify the mass flow model in two stages:
First, we label observations as open when the mass flow rate reaches an opening threshold and fitted a soft-margin linear support vector machine (SVM) with penalty weight on slack variables $C=0.1$ to the pressure measurements.
The SVM boundary determines $a_\mathrm{in}$, $a_\mathrm{out}$, and $p_\mathrm{close}$, allowing the normalized effective areas and their sum to vary between seat height settings.
Afterwards, we fitted the conductance $R^{-1}$ with unweighed nonlinear least squares for data points with ${\Delta p>p_\mathrm{close}}$.
This stage estimates $R_\mathrm{f}$, $e$, and $p_\mathrm{trans}$ using the calibrated forward-flow data points.
\section{Experiments}
\label{sec:experiments}

\subsection{Characterization Setup and Calibration}
\begin{figure}[t]
  \centering
  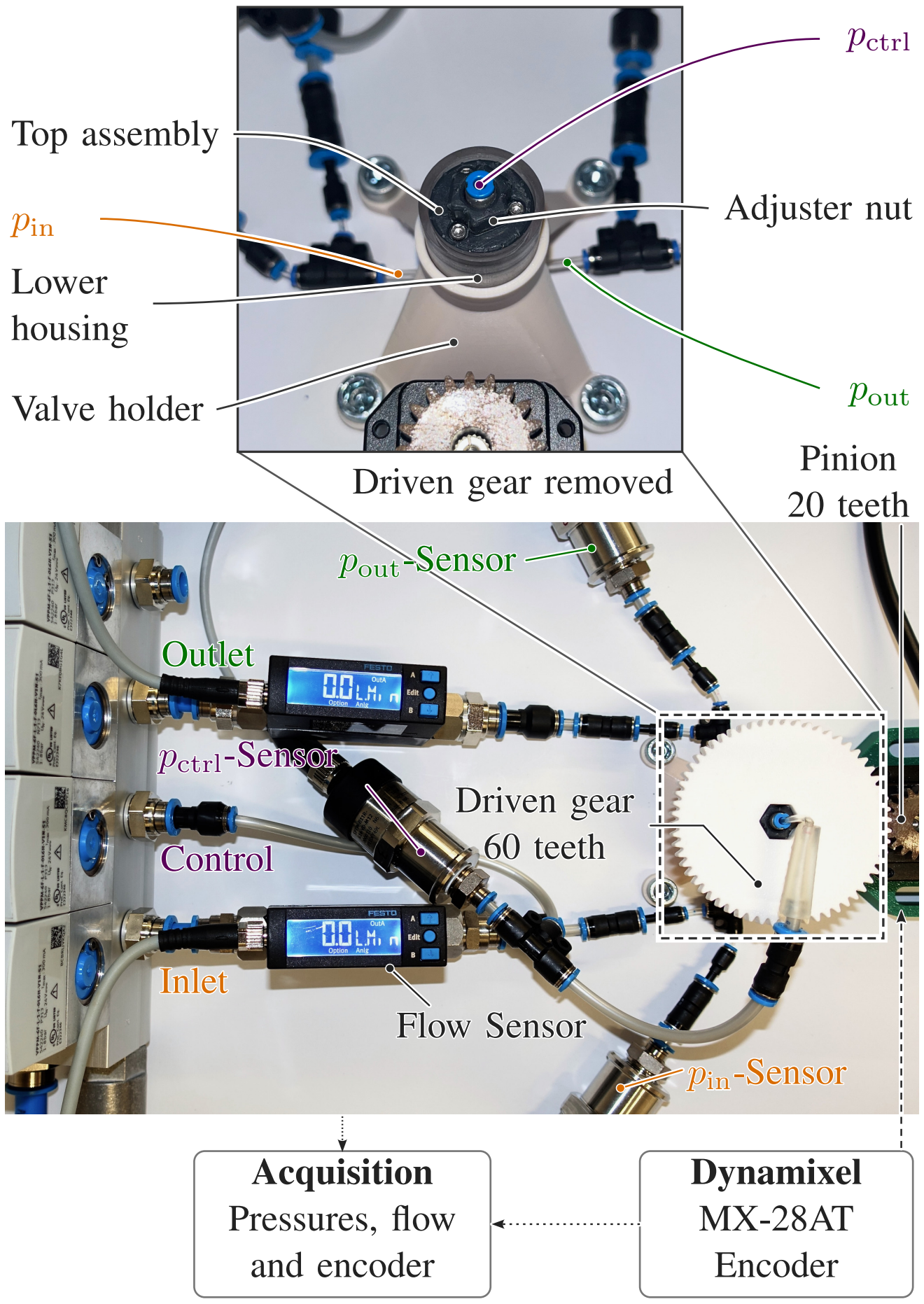
  \caption{Characterization setup with a linked valve detail.
  The enlarged photograph shows the top assembly, adjuster nut, lower housing and valve holder with the driven gear removed, and identifies the inlet, outlet and control ports by $p_\mathrm{in}$, $p_\mathrm{out}$ and $p_\mathrm{ctrl}$.
  In the overview, the MX-28AT motor drives the top assembly through meshing gears; its encoder angle determines the seat height $h$.
  The top, middle and bottom pneumatic lines are outlet, control and inlet, respectively.
  The pressure and flow sensors are labeled; dashed and dotted arrows indicate mechanical coupling and recorded signals.
  }
  \label{fig:characterization}
\end{figure}

To test VarValve across a range of seat heights $h$, we built an automated setup to adjust the seat height and record pressure and mass flow.
Figure~\ref{fig:characterization} shows this setup and an enlarged view of the mounted valve.

A Dynamixel MX-28AT motor with an integrated encoder rotates the top assembly via a gear pair.
A \num{20}-tooth motor pinion drives a \num{60}-tooth gear, giving three motor revolutions per valve revolution and \SI{1}{\milli\metre} axial travel per valve revolution.
The valve holder fixes the lower housing in place such that the top assembly can rotate freely.
Seat height $h$ is determined from incremental measurements of the motor angle while taking into account the gear ratio and the threaded carrier's pitch.
To obtain an absolute height reference, the top assembly was screwed in by hand to the starting position which was defined as the assembly being level with the upper end of the lower housing.
This corresponds to $h=\SI{-0.6}{\milli\metre}$, as inferred from the CAD model.
Using this as a reference, encoder readings where obtained at the start and end of the run and averaged, for each subsequent setting.

To identify the mass flow model at a given seat height setting, we recorded inlet, outlet, and control pressures and flow-sensor signals.
We used three Festo VPPM-6F regulators to set the three desired port pressures, and three \mbox{Festo SPTW-B11R} sensors measured the actual values.
A single forward-flow \mbox{Festo SFAH-100U} sensor was installed upstream of the valve to measure mass flow.
The analysis assumes \SI{21}{\celsius} ambient temperature and \SI{100}{\kilo\pascal} atmospheric pressure.
We obtained absolute pressures by adding this atmospheric pressure to the calibrated gauge pressures.

\subsection{Static Characterization}
\label{sec:static-characterization}
In total, we collected measurement runs at 64 seat heights from $h=\SI{-.6}{\milli\metre}$ to \SI{1.36}{\milli\metre}, in increments of \SI{0.03}{\milli\metre}.

For every seat height setting, we conducted pressure sweeps across all three ports. 
In particular, we commanded pressures from \SIrange{0}{2}{\bar} gauge in \SI{0.2}{\bar} increments, resulting in $11^3=1331$ pressure combinations per seat height setting.
We held each pressure combination for \SI{5}{\second} and sampled the signals at \SI{1}{\kilo\Hz}.
We discarded the first \SI{2}{\second} of each interval to allow the flow to settle, and averaged the remaining \SI{3}{\second}.
The programmed pressure intervals combined to approximately \SI{118}{\hour} across the 64 seat height settings, excluding time for setup and seat adjustment between runs.

We used measured pressures rather than regulator commands to fit the valve model.
For fitting, we only used observations with an inlet--outlet differential exceeding \SI{10}{\kilo\pascal}.
This was done to ensure that the pressure difference led to reliable conductance measurements.
The remainder of the data, mainly backwards flow, was collected but retained for subsequent analysis and is not included in this paper.
For parameter-fitting, we only retained seat height settings, which resulted in at least 10 measured-open observations among these forward-flow observations, using the \SI{0.1}{\milli\gram\per\second} opening threshold.
Settings below this count did not provide sufficient data to fit the flow parameters $R_\mathrm{f}$, $p_\mathrm{trans}$, and $e$ reliably.
The highest six seat height settings were excluded due to this rule.
Notably, at the highest two seat heights (\SI{1.33}{\milli\metre} and \SI{1.36}{\milli\metre}), none of the forward-flow observations reached the \SI{0.1}{\milli\gram\per\second} opening threshold.
That is, the valve never opened for these seat heights and the available pressure differences.

\subsection{Evaluation}
\label{sec:evaluation-protocol}
For each of the retained seat height settings, we identified a set of characterizing model parameters as described in Section~\ref{sec:identification}.
Furthermore, we evaluated how closely VarValve followed the expected flow behavior provided by the model.
We quantified model agreement using the root-mean-square error (RMSE) between predicted and measured mass flow rates, including both open and closed observations.
We assessed the opening boundary with the percentage of misclassified observations, where measured flow of at least \SI{0.1}{\milli\gram\per\second} defined the open class and the model predicted opening for $\Delta p > p_\mathrm{close}$.
This metric evaluates the SVM boundary separately from the complete mass-flow model.
We also report the fraction of retained flow observations classified as measured-open to indicate how much the data supports the conductance fit.
Furthermore, we provide a detailed comparison of the opening boundaries and flow characteristics at two selected seat heights in Section~\ref{sec:results-detailed-sh}.
\section{Results}
\label{sec:results}

\subsection{Valve Characteristic Across Seat Settings}\label{sec:results-all-sh}
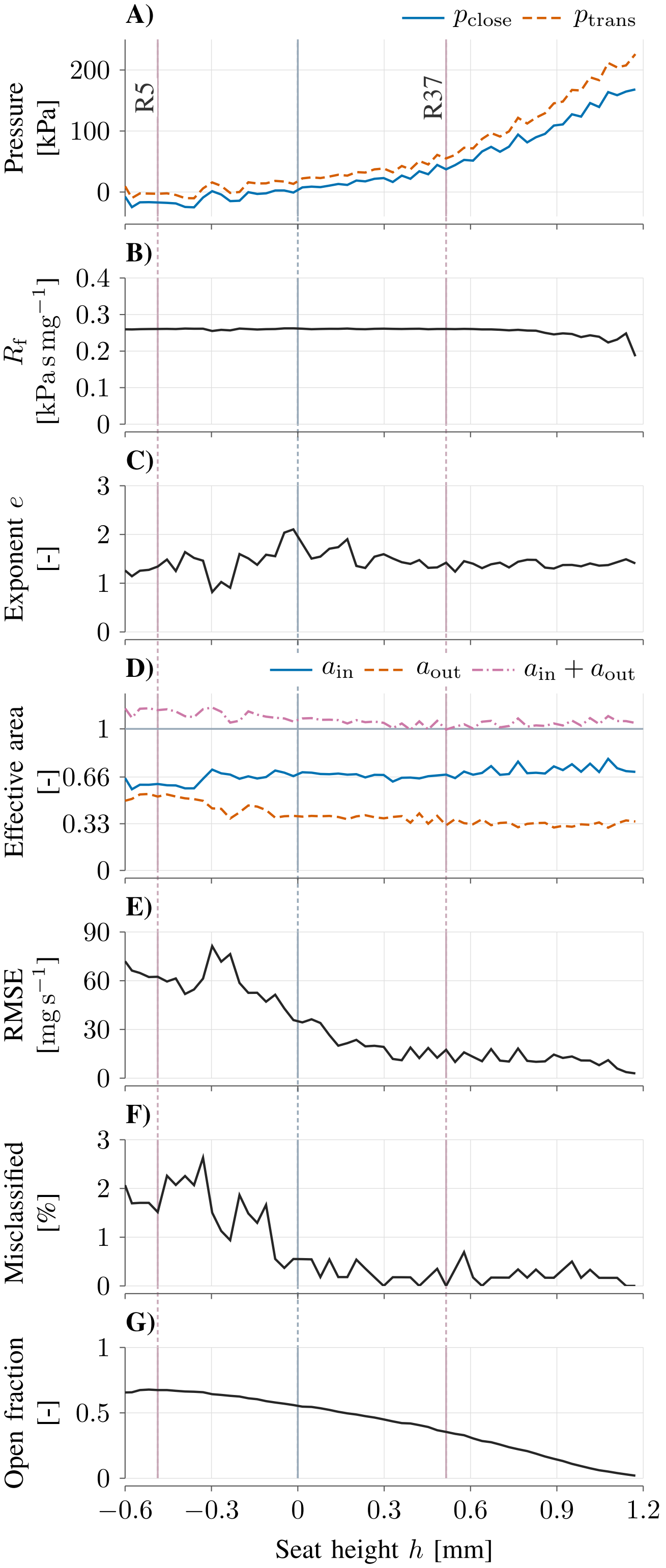
\begin{figure}[!tp]
  \centering
  \begingroup%
\definecolor{fitblue}{RGB}{0,114,178}%
\definecolor{fitorange}{RGB}{213,94,0}%
\definecolor{fitpurple}{RGB}{204,121,167}%
\definecolor{fitzero}{RGB}{151,168,183}%
\definecolor{fitsamples}{RGB}{200,168,183}%
\pgfdeclarelayer{fitbackground}%
\pgfsetlayers{fitbackground,main}%
\makebox[\columnwidth][c]{%
\begin{tikzpicture}
\pgfplotsset{fitaxis/.style={font=\fontsize{10}{12}\selectfont,
  scale only axis,width=\dimexpr\columnwidth-19mm\relax,
  xmin=-0.6,xmax=1.20,xtick={-0.6,-0.3,0,0.3,0.6,0.9,1.2},
  axis lines*=left,axis x line shift=1mm,
  axis line style={black!65,line width=0.4pt},
  xtick pos=bottom,ytick pos=left,tick align=outside,
  tick style={black!65,line width=0.4pt},major tick length=2pt,
  grid=major,major grid style={black!13,line width=0.25pt},
  scaled ticks=false,unbounded coords=jump,
  yticklabel style={/pgf/number format/fixed},
  xticklabel style={/pgf/number format/fixed},
  ylabel style={align=center,at={(axis description cs:-0.18,0.5)},anchor=center},
  legend cell align=left,legend style={at={(0.02,0.98)},anchor=north west,
    draw=none,fill=white,inner sep=0pt,column sep=3pt,row sep=0pt,
    font=\fontsize{10}{12}\selectfont}},
  fitfree/.style={solid,line width=0.85pt,no marks},
  fitprimary/.style={line width=0.85pt,solid},
  fitsecondary/.style={line width=0.85pt,dash pattern=on 3.5pt off 1.8pt},
  fitthird/.style={line width=0.85pt,dash pattern=on 4pt off 1.4pt on 0.7pt off 1.4pt}}
  
\begin{axis}[fitaxis,name=fitA,at={(0cm,16.4cm)},anchor=south west,height=2.3cm,ymin=-40,ymax=250,ytick={0,100,200},ylabel={Pressure\\{[kPa]}},xticklabels=\empty,legend columns=2,legend style={at={(1,1)},anchor=south east,yshift=1mm,column sep=1pt},legend image code/.code={\draw[#1,mark repeat=2,mark phase=2] plot coordinates {(0cm,0cm) (0.275cm,0cm) (0.55cm,0cm)};}]
\addplot[fitsamples,line width=0.65pt,forget plot,no marks] coordinates {(-0.486678059895833,-40) (-0.486678059895833,250)};
\addplot[fitzero,line width=0.65pt,forget plot,no marks] coordinates {(0,-40) (0,250)};
\addplot[fitsamples,line width=0.65pt,forget plot,no marks] coordinates {(0.51519368489583,-40) (0.51519368489583,250)};
\addplot[fitblue,fitprimary,forget plot] table[col sep=comma,x=h_CAD_registered_mm,y=free_p_close_kPa]{figures/results_data/64_setting_forward_free_registered_plot.csv};
\addplot[fitorange,fitsecondary,forget plot] table[col sep=comma,x=h_CAD_registered_mm,y=free_p_trans_kPa]{figures/results_data/64_setting_forward_free_registered_plot.csv};
\addlegendimage{fitblue,fitprimary}
\addlegendentry{$p_\mathrm{close}$}
\addlegendimage{fitorange,fitsecondary}
\addlegendentry{$p_\mathrm{trans}$}
\coordinate (fitbboxA) at (axis description cs:1,1);
\coordinate (fitzeroA) at (axis cs:0,250);
\coordinate (fitrunFiveA) at (axis cs:-0.486678059895833,250);
\coordinate (fitrunThirtySevenA) at (axis cs:0.51519368489583,250);
\node[font=\fontsize{10}{12}\selectfont,rotate=90,text=black!80,inner sep=0.4mm,fill=white] at ([xshift=-1.75mm]axis cs:-0.486678059895833,155) {R5};
\node[font=\fontsize{10}{12}\selectfont,rotate=90,text=black!80,inner sep=0.4mm,fill=white] at ([xshift=-1.75mm]axis cs:0.51519368489583,155) {R37};
\end{axis}
\node[font=\fontsize{10}{12}\selectfont,anchor=south west,inner sep=0pt] at ([yshift=1.5mm]fitA.north west) {\textbf{A)}};

\begin{axis}[fitaxis,name=fitB,at={(0cm,13.7cm)},anchor=south west,height=1.9cm,ymin=0,ymax=0.4,ytick={0,0.1,0.2,0.3,0.4},ylabel={$R_\mathrm{f}$\\{[$\mathrm{kPa\,s\,mg^{-1}}$]}},xticklabels=\empty]
\addplot[fitsamples,line width=0.65pt,forget plot,no marks] coordinates {(-0.486678059895833,0) (-0.486678059895833,0.4)};
\addplot[fitzero,line width=0.65pt,forget plot,no marks] coordinates {(0,0) (0,0.4)};
\addplot[fitsamples,line width=0.65pt,forget plot,no marks] coordinates {(0.51519368489583,0) (0.51519368489583,0.4)};
\addplot[black!85,fitfree,forget plot] table[col sep=comma,x=h_CAD_registered_mm,y=free_R_f_kPa_s_per_mg]{figures/results_data/64_setting_forward_free_registered_plot.csv};
\end{axis}
\node[font=\fontsize{10}{12}\selectfont,anchor=south west,inner sep=0pt] at ([yshift=1.5mm]fitB.north west) {\textbf{B)}};

\begin{axis}[fitaxis,name=fitC,at={(0cm,11.0cm)},anchor=south west,height=1.9cm,ymin=0,ymax=3,ytick={0,1,2,3},ylabel={Exponent $e$\\{[-]}},xticklabels=\empty]
\addplot[fitsamples,line width=0.65pt,forget plot,no marks] coordinates {(-0.486678059895833,0) (-0.486678059895833,3)};
\addplot[fitzero,line width=0.65pt,forget plot,no marks] coordinates {(0,0) (0,3)};
\addplot[fitsamples,line width=0.65pt,forget plot,no marks] coordinates {(0.51519368489583,0) (0.51519368489583,3)};
\addplot[black!85,fitfree,forget plot] table[col sep=comma,x=h_CAD_registered_mm,y=free_e]{figures/results_data/64_setting_forward_free_registered_plot.csv};
\end{axis}
\node[font=\fontsize{10}{12}\selectfont,anchor=south west,inner sep=0pt] at ([yshift=1.5mm]fitC.north west) {\textbf{C)}};

\begin{axis}[fitaxis,name=fitD,at={(0cm,7.9cm)},anchor=south west,height=2.3cm,ymin=0,ymax=1.25,ytick={0,0.33,0.66,1},ylabel={Effective area\\{[-]}},xticklabels=\empty,legend columns=4,legend style={at={(1,1)},anchor=south east,yshift=1mm,column sep=1pt},legend image code/.code={\draw[#1,mark repeat=2,mark phase=2] plot coordinates {(0cm,0cm) (0.275cm,0cm) (0.55cm,0cm)};}]
\addplot[fitsamples,line width=0.65pt,forget plot,no marks] coordinates {(-0.486678059895833,0) (-0.486678059895833,1.25)};
\addplot[fitzero,line width=0.65pt,forget plot,no marks] coordinates {(0,0) (0,1.25)};
\addplot[fitsamples,line width=0.65pt,forget plot,no marks] coordinates {(0.51519368489583,0) (0.51519368489583,1.25)};
\addplot[fitzero,solid,line width=0.65pt,forget plot,no marks] coordinates {(-0.6,1) (1.2,1)};
\addplot[fitblue,fitprimary,forget plot] table[col sep=comma,x=h_CAD_registered_mm,y=free_a_in]{figures/results_data/64_setting_forward_free_registered_plot.csv};
\addplot[fitorange,fitsecondary,forget plot] table[col sep=comma,x=h_CAD_registered_mm,y=free_a_out]{figures/results_data/64_setting_forward_free_registered_plot.csv};
\addplot[fitpurple,fitthird,forget plot] table[col sep=comma,x=h_CAD_registered_mm,y=free_a_sum]{figures/results_data/64_setting_forward_free_registered_plot.csv};
\addlegendimage{fitblue,fitprimary}
\addlegendentry{$a_\mathrm{in}$}
\addlegendimage{fitorange,fitsecondary}
\addlegendentry{$a_\mathrm{out}$}
\addlegendimage{fitpurple,fitthird}
\addlegendentry{$a_\mathrm{in}+a_\mathrm{out}$}
\end{axis}
\node[font=\fontsize{10}{12}\selectfont,anchor=south west,inner sep=0pt] at ([yshift=1.5mm]fitD.north west) {\textbf{D)}};

\begin{axis}[fitaxis,name=fitE,at={(0cm,5.2cm)},anchor=south west,height=1.9cm,ymin=0,ymax=90,ytick={0,30,60,90},ylabel={RMSE\\{[$\mathrm{mg\,s^{-1}}$]}},xticklabels=\empty]
\addplot[fitsamples,line width=0.65pt,forget plot,no marks] coordinates {(-0.486678059895833,0) (-0.486678059895833,90)};
\addplot[fitzero,line width=0.65pt,forget plot,no marks] coordinates {(0,0) (0,90)};
\addplot[fitsamples,line width=0.65pt,forget plot,no marks] coordinates {(0.51519368489583,0) (0.51519368489583,90)};
\addplot[black!85,fitfree,forget plot] table[col sep=comma,x=h_CAD_registered_mm,y=free_flowRMSE_mg_per_s]{figures/results_data/64_setting_forward_free_registered_plot.csv};
\end{axis}
\node[font=\fontsize{10}{12}\selectfont,anchor=south west,inner sep=0pt] at ([yshift=1.5mm]fitE.north west) {\textbf{E)}};

\begin{axis}[fitaxis,name=fitF,at={(0cm,2.5cm)},anchor=south west,height=1.9cm,ymin=0,ymax=3,ytick={0,1,2,3},ylabel={Misclassified\\{[\%]}},xticklabels=\empty]
\addplot[fitsamples,line width=0.65pt,forget plot,no marks] coordinates {(-0.486678059895833,0) (-0.486678059895833,3)};
\addplot[fitzero,line width=0.65pt,forget plot,no marks] coordinates {(0,0) (0,3)};
\addplot[fitsamples,line width=0.65pt,forget plot,no marks] coordinates {(0.51519368489583,0) (0.51519368489583,3)};
\addplot[black!85,fitfree,forget plot] table[col sep=comma,x=h_CAD_registered_mm,y=free_misclassified_percent]{figures/results_data/64_setting_forward_free_registered_plot.csv};
\end{axis}
\node[font=\fontsize{10}{12}\selectfont,anchor=south west,inner sep=0pt] at ([yshift=1.5mm]fitF.north west) {\textbf{F)}};

\begin{axis}[fitaxis,name=fitG,at={(0cm,0cm)},anchor=south west,height=1.7cm,ymin=0,ymax=1,ytick={0,0.5,1},ylabel={Open fraction\\{[-]}},xlabel={Seat height $h$ [mm]},xlabel style={yshift=0mm}]
\addplot[fitsamples,line width=0.65pt,forget plot,no marks] coordinates {(-0.486678059895833,0) (-0.486678059895833,1)};
\addplot[fitzero,line width=0.65pt,forget plot,no marks] coordinates {(0,0) (0,1)};
\addplot[fitsamples,line width=0.65pt,forget plot,no marks] coordinates {(0.51519368489583,0) (0.51519368489583,1)};
\addplot[black!85,fitfree,forget plot] table[col sep=comma,x=h_CAD_registered_mm,y expr=\thisrow{measuredOpenCount}/\thisrow{forwardPointCount}]{figures/results_data/64_setting_forward_free_registered_plot.csv};
\coordinate (fitbboxG) at (axis description cs:0,0);
\coordinate (fitzeroG) at (axis cs:0,0);
\coordinate (fitrunFiveG) at (axis cs:-0.486678059895833,0);
\coordinate (fitrunThirtySevenG) at (axis cs:0.51519368489583,0);
\end{axis}
\node[font=\fontsize{10}{12}\selectfont,anchor=south west,inner sep=0pt] at ([yshift=1.5mm]fitG.north west) {\textbf{G)}};

\begin{pgfonlayer}{fitbackground}
\draw[fitzero,line width=0.65pt,dash pattern=on 1.6pt off 1.2pt] (fitzeroG) -- (fitzeroA);
\draw[fitsamples,line width=0.65pt,dash pattern=on 1.6pt off 1.2pt] (fitrunFiveG) -- (fitrunFiveA);
\draw[fitsamples,line width=0.65pt,dash pattern=on 1.6pt off 1.2pt] (fitrunThirtySevenG) -- (fitrunThirtySevenA);
\end{pgfonlayer}
\pgfresetboundingbox
\path[use as bounding box] ([xshift=-16mm,yshift=-11.5mm]fitbboxG) rectangle ([xshift=3mm,yshift=5.5mm]fitbboxA);
\end{tikzpicture}%
}%
\endgroup%
  \caption{%
    Free per-setting fits for 58 retained settings, plotted over \mbox{seat height $h$}:
    A) Closing pressure (blue, solid) and transition pressure (orange, dashed); B--C) fixed resistance and exponent; D) normalized effective areas (inlet blue, solid; outlet orange, dashed), and their sum (purple, dash-dot);
    E--F) In-sample mass-flow RMSE and misclassification percentage;
    G) Measured-open fraction among all retained observations.
    Vertical R5 and R37 references locate the examples in Figure~\ref{fig:fixed-setting}.
    Runs with fewer than ten measured-open observations are omitted.
}
  \label{fig:seat-trends}
\end{figure}

We retained 58 of the 64 settings, spanning seat heights from \SI{-0.60}{\milli\metre} to \SI{1.17}{\milli\metre}.
Figure~\ref{fig:seat-trends} reports the identified parameter values for the pressures $p_\mathrm{close}$ and $p_\mathrm{trans}$ in panel~A), followed by fixed resistance $R_\mathrm{f}$, exponent $e$, effective areas $a_\mathrm{in}$ and $a_\mathrm{out}$, and their sum $a_\mathrm{in}+a_\mathrm{out}$ (B--D).
Mass-flow RMSE, the percentage of misclassified observations, and the measured-open fraction are displayed in the remaining panels.
In the following, we separate our analysis into two regimes: positive (\SI{0}{\milli\metre} to \SI{1.17}{\milli\metre}) and negative (\SI{-0.60}{\milli\metre} to \SI{0}{\milli\metre}) seat height values.

At \textbf{positive seat heights}, the fitted pressures $p_\mathrm{close}$ and $p_\mathrm{trans}$ substantially increased with height, while fixed resistance $R_\mathrm{f}$, effective areas $a_\mathrm{in}$ and $a_\mathrm{out}$, and exponent $e$ remained approximately constant.
To quantify these changes over the varying seat heights, we fitted an affine function to each parameter value.
The average slope was \SI{146}{\kilo\Pa\per\milli\metre} for $p_\mathrm{close}$ and \SI{179}{\kilo\Pa\per\milli\metre} for $p_\mathrm{trans}$.
In absolute values, $p_\mathrm{close}$ rose from \SI{7.6}{\kilo\Pa} ($h=0$) to \SI{168}{\kilo\Pa} ($h=1.17$), and $p_\mathrm{trans}$ from \SI{22}{\kilo\Pa} to \SI{226}{\kilo\Pa}.
In contrast, the slope for $R_\mathrm{f}$ was only \SI{-0.03}{\kilo\Pa\second\per\milli\gram\per\milli\metre}, with a mean value of \SI{0.26}{\kilo\pascal\second\per\milli\gram} and the slope for $e$ was \SI{-0.22}{\per\milli\metre}, with a mean value of \num{1.45}.
Similarly, the effective areas $a_\mathrm{in}$ ($a_\mathrm{out}$) had a slope of \SI{0.05}{\per\milli\metre} (\SI{-0.06}{\per\milli\metre}) and a mean value of \num{0.69} (\num{0.35}).
Their sum was consistently close to \num{1} (mean \num{1.04}), spanning values in the range \num{0.99}--\num{1.09}.
Fitting errors at positive seat heights were a median mass-flow RMSE of \SI{12.8}{\milli\gram\per\second} and a median misclassification of \SI{0.18}{\percent}.
For comparison, the maximally observed flow was \SI{690}{\milli\gram\per\second}.

At \textbf{negative seat heights}, the affine fits explained little of the variation.
The average slope was \SI{37}{\kilo\Pa\per\milli\metre} for $p_\mathrm{close}$ and \SI{38}{\kilo\Pa\per\milli\metre} for $p_\mathrm{trans}$.
In absolute values, $p_\mathrm{close}$ ranged from \SI{-25.0}{\kilo\Pa} to \SI{2.5}{\kilo\Pa} (mean \SI{-10.5}{\kilo\Pa}) and $p_\mathrm{trans}$ from \SI{-10.2}{\kilo\Pa} to \SI{18.3}{\kilo\Pa} (mean \SI{4.4}{\kilo\Pa}).
The slope for $R_\mathrm{f}$ was \SI{0.001}{\kilo\Pa\second\per\milli\gram\per\milli\metre}, with a mean value of \SI{0.26}{\kilo\pascal\second\per\milli\gram}, and the slope for $e$ was \SI{0.89}{\per\milli\metre}, with a mean value of \num{1.41}.
The effective areas $a_\mathrm{in}$ ($a_\mathrm{out}$) had a slope of \SI{0.16}{\per\milli\metre} (\SI{-0.27}{\per\milli\metre}) and a mean value of \num{0.64} (\num{0.46}).
Their sum had a mean of \num{1.11}, spanning values in the range \num{1.04}--\num{1.15}.
Fitting errors at negative seat heights were substantially larger, with a median mass-flow RMSE of \SI{60.4}{\milli\gram\per\second} and a median misclassification of \SI{1.68}{\percent}.

\subsection{Detailed Characterization of Two Settings}\label{sec:results-detailed-sh}
\begin{figure}[t]
  \centering
  \begingroup%
\definecolor{fixedblue}{RGB}{0,114,178}%
\definecolor{fixedorange}{RGB}{213,94,0}%
\noindent\makebox[\columnwidth][c]{%
\begin{tikzpicture}[font=\fontsize{10}{11}\selectfont]
\pgfplotsset{fixedaxis/.style={font=\fontsize{10}{11}\selectfont,
  scale only axis,width=31.36mm,
  axis lines*=left,axis x line shift=1mm,
  axis line style={black!65,line width=0.4pt},
  xtick pos=bottom,ytick pos=left,tick align=outside,
  tick style={black!65,line width=0.4pt},major tick length=2pt,
  grid=major,major grid style={black!13,line width=0.25pt},
  scaled ticks=false,unbounded coords=jump,
  yticklabel style={/pgf/number format/fixed},
  xticklabel style={/pgf/number format/fixed},
  ylabel style={at={(axis description cs:-0.29,0.5)},anchor=center},
  xlabel style={at={(axis description cs:0.5,-0.20)},anchor=north}},
  fixedopen/.style={only marks,mark=*,mark size=0.65pt,fixedblue},
  fixedclosed/.style={only marks,mark=square,mark size=0.65pt,fixedorange,line width=0.4pt},
  fixedwrong/.style={only marks,mark=o,mark size=1.65pt,black,line width=0.55pt},
  fixedmodel/.style={black!90,line width=0.8pt,no marks}}
\begin{scope}[local bounding box=fixedlegend,yshift=3.5mm]
\draw[fixedblue] plot[mark=*,mark size=1pt] coordinates {(10mm,91mm)};
\node[anchor=west,inner sep=0pt] at (13mm,91mm) {Measured open};
\draw[fixedorange,line width=0.5pt] plot[mark=square,mark size=1.1pt] coordinates {(52mm,91mm)};
\node[anchor=west,inner sep=0pt] at (55mm,91mm) {Measured closed};
\draw[black,line width=0.55pt] plot[mark=o,mark size=1.65pt] coordinates {(10mm,86.5mm)};
\node[anchor=west,inner sep=0pt] at (13mm,86.5mm) {Misclassified};
\draw[black!90,line width=0.8pt] (50mm,86.5mm) -- (54mm,86.5mm);
\node[anchor=west,inner sep=0pt] at (55mm,86.5mm) {Boundary / model};
\end{scope}
\draw[black!12,line width=0.4pt] ([shift={(-1.5mm,-1.5mm)}]fixedlegend.south west) rectangle ([shift={(1.5mm,1.5mm)}]fixedlegend.north east);
\node[anchor=south west,inner sep=0pt] at (13mm,80.5mm) {\textbf{A)} Run 5};
\node[anchor=south west,inner sep=0pt] at (13mm,76.8mm) {$h=\SI{-0.49}{\milli\metre}$};
\begin{axis}[fixedaxis,name=fixedA,axis x line shift=0mm,at={(13mm,44mm)},anchor=south west,
  height=31.36mm,xmin=90,xmax=340,ymin=90,ymax=340,xtick={100,200,300},ytick={100,200,300},
  xlabel={$a_\mathrm{in}p_\mathrm{in}+a_\mathrm{out}p_\mathrm{out}$ [kPa]},ylabel={$p_\mathrm{ctrl}$ [kPa]}]
\addplot[fixedclosed,restrict expr to domain={\thisrow{measuredOpen}}{0:0}] table[col sep=comma,x=weightedPressure_kPa,y=p_ctrl_abs_kPa]{figures/results_data/fixed_setting_run_05_points.csv};
\addplot[fixedopen,restrict expr to domain={\thisrow{measuredOpen}}{1:1}] table[col sep=comma,x=weightedPressure_kPa,y=p_ctrl_abs_kPa]{figures/results_data/fixed_setting_run_05_points.csv};
\addplot[fixedmodel] coordinates {(90,107.082642595387) (340,357.082642595387)};
\addplot[fixedwrong,restrict expr to domain={\thisrow{misclassified}}{1:1}] table[col sep=comma,x=weightedPressure_kPa,y=p_ctrl_abs_kPa]{figures/results_data/fixed_setting_run_05_points.csv};
\end{axis}
\node[anchor=south west,inner sep=0pt] at (55mm,80.5mm) {\textbf{B)} Run 37};
\node[anchor=south west,inner sep=0pt] at (55mm,76.8mm) {$h=\SI{0.51}{\milli\metre}$};
\begin{axis}[fixedaxis,name=fixedB,axis x line shift=0mm,at={(55mm,44mm)},anchor=south west,
  height=31.36mm,xmin=90,xmax=340,ymin=90,ymax=340,xtick={100,200,300},ytick={100,200,300},
  xlabel={$a_\mathrm{in}p_\mathrm{in}+a_\mathrm{out}p_\mathrm{out}$ [kPa]},yticklabels=\empty]
\addplot[fixedclosed,restrict expr to domain={\thisrow{measuredOpen}}{0:0}] table[col sep=comma,x=weightedPressure_kPa,y=p_ctrl_abs_kPa]{figures/results_data/fixed_setting_run_37_points.csv};
\addplot[fixedopen,restrict expr to domain={\thisrow{measuredOpen}}{1:1}] table[col sep=comma,x=weightedPressure_kPa,y=p_ctrl_abs_kPa]{figures/results_data/fixed_setting_run_37_points.csv};
\addplot[fixedmodel] coordinates {(90,52.7538254517533) (340,302.753825451753)};
\end{axis}
\node[anchor=south west,inner sep=0pt] at (13mm,28mm) {\textbf{C)}};
\begin{axis}[fixedaxis,name=fixedC,at={(13mm,0mm)},anchor=south west,
  height=26mm,xmin=-200,xmax=250,ymin=-0.25,ymax=4.25,xtick={-200,0,200},ytick={0,2,4},
  xlabel={$\Delta p$ [kPa]},ylabel={$R^{-1}$ [mg\,kPa$^{-1}$\,s$^{-1}$]}]
\addplot[fixedclosed,restrict expr to domain={\thisrow{measuredOpen}}{0:0}] table[col sep=comma,x=deltaPressure_kPa,y=conductance_mg_per_kPa_s]{figures/results_data/fixed_setting_run_05_points.csv};
\addplot[fixedopen,restrict expr to domain={\thisrow{measuredOpen}}{1:1}] table[col sep=comma,x=deltaPressure_kPa,y=conductance_mg_per_kPa_s]{figures/results_data/fixed_setting_run_05_points.csv};
\addplot[fixedmodel] table[col sep=comma,x=deltaPressure_kPa,y=conductance_mg_per_kPa_s]{figures/results_data/fixed_setting_run_05_curve.csv};
\addplot[fixedwrong,restrict expr to domain={\thisrow{misclassified}}{1:1}] table[col sep=comma,x=deltaPressure_kPa,y=conductance_mg_per_kPa_s]{figures/results_data/fixed_setting_run_05_points.csv};
\end{axis}
\node[anchor=south west,inner sep=0pt] at (55mm,28mm) {\textbf{D)}};
\begin{axis}[fixedaxis,name=fixedD,at={(55mm,0mm)},anchor=south west,
  height=26mm,xmin=-200,xmax=250,ymin=-0.25,ymax=4.25,xtick={-200,0,200},ytick={0,2,4},
  xlabel={$\Delta p$ [kPa]},yticklabels=\empty]
\addplot[fixedclosed,restrict expr to domain={\thisrow{measuredOpen}}{0:0}] table[col sep=comma,x=deltaPressure_kPa,y=conductance_mg_per_kPa_s]{figures/results_data/fixed_setting_run_37_points.csv};
\addplot[fixedopen,restrict expr to domain={\thisrow{measuredOpen}}{1:1}] table[col sep=comma,x=deltaPressure_kPa,y=conductance_mg_per_kPa_s]{figures/results_data/fixed_setting_run_37_points.csv};
\addplot[fixedmodel] table[col sep=comma,x=deltaPressure_kPa,y=conductance_mg_per_kPa_s]{figures/results_data/fixed_setting_run_37_curve.csv};
\end{axis}
\pgfresetboundingbox
\path[use as bounding box] (0mm,-10mm) rectangle (86.36mm,98mm);
\end{tikzpicture}%
}%
\endgroup%
  \caption{Forward-flow characteristics of run 5 (left, ${h=\SI{-0.49}{\milli\metre}}$) and run 37 (right, $h=\SI{0.51}{\milli\metre}$).
    A--B) Measured open/closed classes and the projected linear SVM boundary, using absolute port pressures; black rings mark SVM misclassifications.
    C--D) Measured conductance $R^{-1}$ and the model fit across equivalent pressure $\Delta p$.
    All retained observations, including negative corrected conductances, are shown. 
    }
  \label{fig:fixed-setting}
\end{figure}
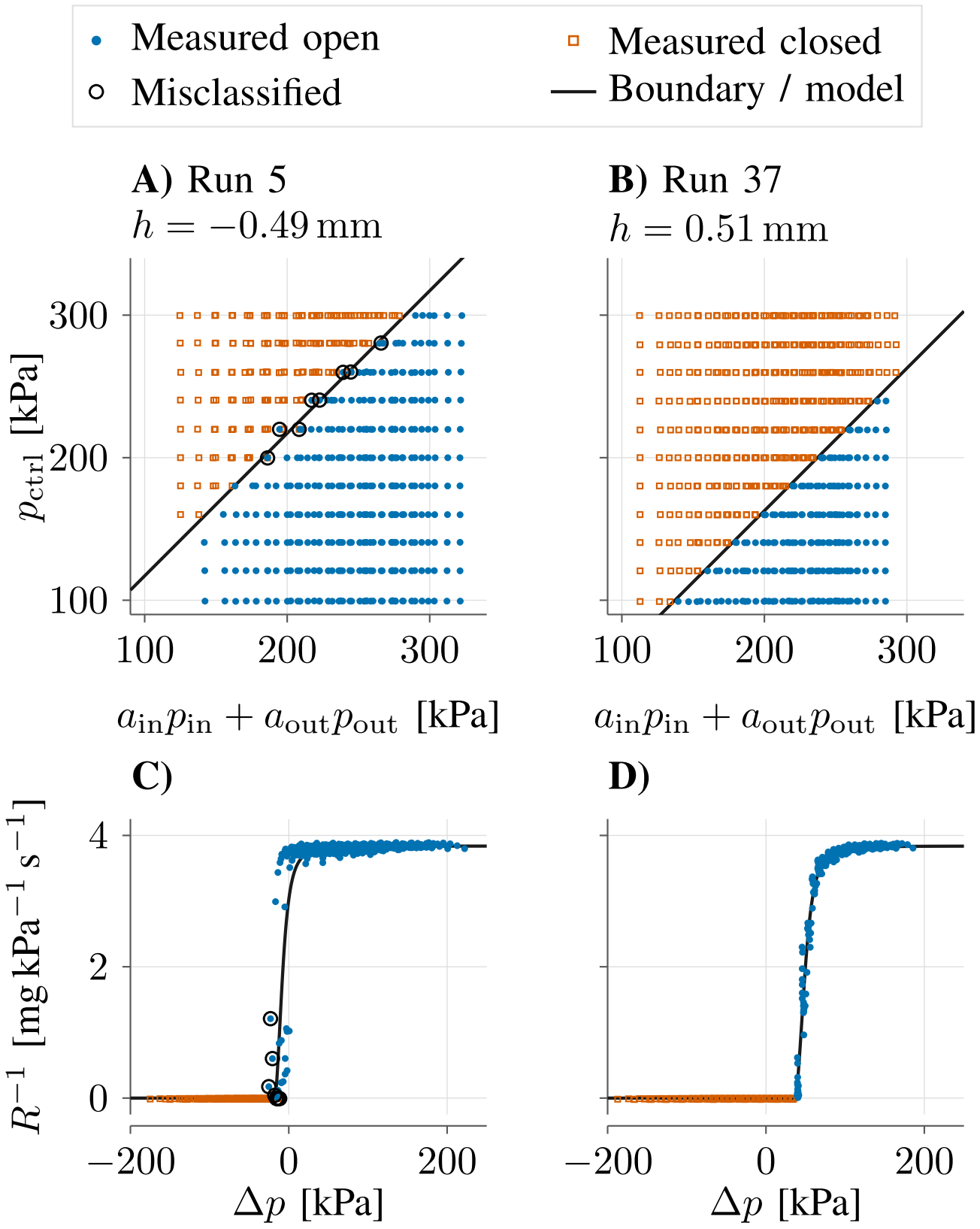

Two fixed settings illustrate the contrast between low and high seat heights.
Figure~\ref{fig:fixed-setting} compares a seat height of ${h=\SI{-0.49}{\milli\metre}}$ (run 5) with a seat height of $h=\SI{0.51}{\milli\metre}$ (run 37), marked by R5 and R37 in Figure~\ref{fig:seat-trends}.
Panels~A) and B) project each observation onto the weighted flow-side pressure ($a_\mathrm{in}p_\mathrm{in}+a_\mathrm{out}p_\mathrm{out}$) and control pressure.
The SVM plane then appears as the line ${p_\mathrm{ctrl}=a_\mathrm{in}p_\mathrm{in}+a_\mathrm{out}p_\mathrm{out}-p_\mathrm{close}}$, preserving the predicted class of every observation.
Panels~C) and D) compare measured conductance $R^{-1}$ with the fitted model as a function of $\Delta p$.

While the overall shape and asymptotic behavior of the opening characteristic (determined by $R_f$ and $e$) are comparable between these two runs, the characteristic is shifted towards higher pressure values by about \SI{55}{\kilo\Pa}.
Similarly, the SVM plane separating open and closed conditions has shifted towards lower equivalent pressures $a_\mathrm{in}p_\mathrm{in}+a_\mathrm{out}p_\mathrm{out}$.

\section{Discussion and Conclusion}
\label{sec:discussion}

Adjusting the seat height changed the valve's opening characteristic without the need for replacing or re-manufacturing any parts.
At positive seat heights, the fitted closing and transition pressures generally increased with height, spanning valve opening behaviors that were balanced between open/closed ($h=0$) all the way to entirely closed ($h\ge\SI{1.33}{\milli\meter}$) for the pressures applied in our evaluation.
In contrast, fixed resistance, effective areas, and exponent of the opening characteristic changed little over most settings.
This suggests that our variable seat adjustment could help match the valve's opening behavior to the pressures required in a fluidic circuit, without affecting the other characteristics of the valve.
Our measurements demonstrated that both pressures, $p_\mathrm{close}$ and $p_\mathrm{trans}$, were shifting together.
The valve does not allow independent adjustment of the two.
Across the positive seat heights, the underlying flow model \cite{dai2024valves} matched the data very well and can thus be used for a model-based design and simulation of circuits.
For negative seat heights the trends were not as clear, and model fitting proved more difficult.
This is not surprising, as the model in \cite{dai2024valves} assumes a stiffening behavior of the membrane.

Overall, the higher closing and transition pressures are consistent with a greater membrane preload.
For a circular membrane, the preload force is expected to rise roughly with the third power of the central deformation, which is consistent with the nonlinear increase in pressure values (Figure~\ref{fig:seat-trends}A).
The stable fixed resistance is consistent with the fixed flow passages remaining unchanged during adjustment.

The strongest limitation in our experimental protocol, was the definition of an absolute zero in the seat height measurements, which was based on a manual alignment of top and bottom assemblies.
Taking this and manufacturing tolerances into account, it is possible that a true physical seat height of zero deviates slightly from $h=0$ as reported in this paper.
Of course, any relative measurements are unaffected by this calibration issue.
In fact, these uncertainties, paired with the high sensitivity of the valve characteristic against changes in seat-height, motivate the use of such adjustable devices, as the required opening behavior can be carefully adpated after manufacturing.
A second challenge in the experimental protocol was the definition of the opening criterion.
In this work, we labeled observations as \textit{open} when the measured flow reached \SI{0.1}{\milli\gram\per\second}, which is below the flow sensor's specified measuring range.
However, repeating the identification with thresholds of 10 and \SI{20}{\milli\gram\per\second} retained the same 58 settings and did not change the trends: the closing and transition pressures still increased with seat height, and the fixed resistance stayed near \SI{0.26}{\kilo\pascal\second\per\milli\gram}.
Only the closing pressure shifted upwards, as it marks the equivalent pressure at which the measured flow first exceeds the threshold.

Overall, the experiments demonstrate reliably that \mbox{VarValve} can change its opening behavior after assembly.
This is particularly useful to determine the pressure gain of such a valve, as it is needed in logic circuits, including gates and inverter logic \cite{Weaver2010PressureGainValves}.
An even more precise adjustement will be needed in analog circuitry, as for example a operational amplifier.
Realizing such devices will be the next step in our work.

\section*{Acknowledgment}
OpenAI's ChatGPT was used to write the scripts for the automated data collection (Experiments Section).

\bibliographystyle{IEEEtran}
\bibliography{references}
\end{document}